\ifdefined\pdfoutput\pdfoutput=1\fi
\def\ARXIV{}
\documentclass[journal]{IEEEtran}
\usepackage{iftex}
\usepackage[T1]{fontenc}
\usepackage{cite}
\usepackage{amsmath,amssymb,amsthm,graphicx,booktabs,xcolor}
\newtheorem{proposition}{Proposition}
\newtheorem{corollary}{Corollary}
\newcommand{\bth}{\boldsymbol{\theta}}
\newcommand{\bdl}{\boldsymbol{\delta}}
\newcommand{\Phib}{\boldsymbol{\Phi}}
\newcommand{\one}{\mathbf 1}
\ifdefined\ARXIV
\usepackage{catchfile}
\newcommand{\suppin}[1]{#1}
\newcommand{\supp}[1]{(#1)}
\newtheorem*{propA}{Proposition 1}
\newtheorem*{corA}{Corollary 1}
\newtheorem*{propB}{Proposition 2}
\newtheorem*{corB}{Corollary 2}
\newtheorem{lemma}{Lemma}

\else
\newcommand{\suppin}[1]{\cite[#1]{xiang2026arxiv}}
\newcommand{\supp}[1]{\cite[#1]{xiang2026arxiv}}
\fi

\begin{document}
\bstctlcite{IEEEexample:BSTcontrol}
\title{From Snapshots to Sequences: Track-Anchored Biomechanical Smoothing for Continuous Sparse-Data Liver
Registration}
\newcommand{\fundingnote}{This work was supported by Vanderbilt University's Innovation Catalyst Fund. The
content is solely the responsibility of the authors and does not necessarily represent the official views of
Vanderbilt University.}
\newcommand{\affilnote}{B. Xiang is with the Department of Biomedical Engineering, Vanderbilt University,
Nashville, TN 37235 USA, and also with Xiangshu MedTech, Hangzhou, China (e-mail: bowen.xiang@vanderbilt.edu).
D. Su is with the Department of Computer Science, Vanderbilt University, Nashville, TN 37235 USA
(e-mail: dingjie.su@vanderbilt.edu).}
\ifdefined\ARXIV
\author{Bowen~Xiang and Dingjie~Su%
\thanks{This work has been submitted to the IEEE for possible publication. Copyright may be transferred without
notice, after which this version may no longer be accessible. \fundingnote{} \affilnote}}
\markboth{Preprint submitted to IEEE Transactions on Medical Imaging}%
{Xiang and Su: Track-Anchored Biomechanical Smoothing for Sparse-Data Liver Registration}
\else
\author{Bowen~Xiang and Dingjie~Su%
\thanks{\fundingnote}%
\thanks{\affilnote}}
\markboth{IEEE Transactions on Medical Imaging, Vol. XX, No. XX, 2026}%
{Xiang and Su: Track-Anchored Biomechanical Smoothing for Sparse-Data Liver Registration}
\fi
\maketitle

\begin{abstract}
Laparoscopic liver registration sees a small surface patch at a time; pooling patches over a video
fails because the organ deforms. We present TRACE, a fixed-lag smoother over a reduced biomechanical state
that fuses surface depth with tracked points whose material identity is latent. We prove that a track
carries a single absolute degree of freedom, all others relative, so tracks transport accumulated evidence
through deformation rather than add absolute accuracy, and that persistent observation error, measured on
real stereo video, caps pooled evidence. Two pre-registered simulation tests (240 unseen sequences each),
on an analytic liver and, unchanged, a patient-moulded phantom, compared TRACE with two mechanics-free
interpolations of the same tracks, tuned in their favour. On displaced targets TRACE reduced target
registration error by 0.35--0.49 and 0.24--0.52\,mm ($p<0.001$), and under a hidden support
change by 0.51--0.95 and 0.83--1.44\,mm. The gain grew with displacement, to 0.47--1.06 and
0.73--1.56\,mm at 5--8\,mm. In a third such test, a restoring motion prior at least halved its static drift
under repeated manipulation, keeping these gains. On real porcine video (development specimen), TRACE beat
track-free methods and frozen bindings on displaced points (2.04 against 3.96 and 2.43\,mm); frozen bindings
were nine times more overconfident, as predicted. With the camera on the instrument, where interpolation
matched the model in simulation, an interpolation tuned in hindsight was better (1.63\,mm), and TRACE
reported spurious motion at static points, which the restoring prior increased. Calibrated 95\,\% regions
covered 0.85--0.99 of targets.
\end{abstract}


\section{Introduction}
\begin{figure*}[t]
\centering
\includegraphics[width=\textwidth]{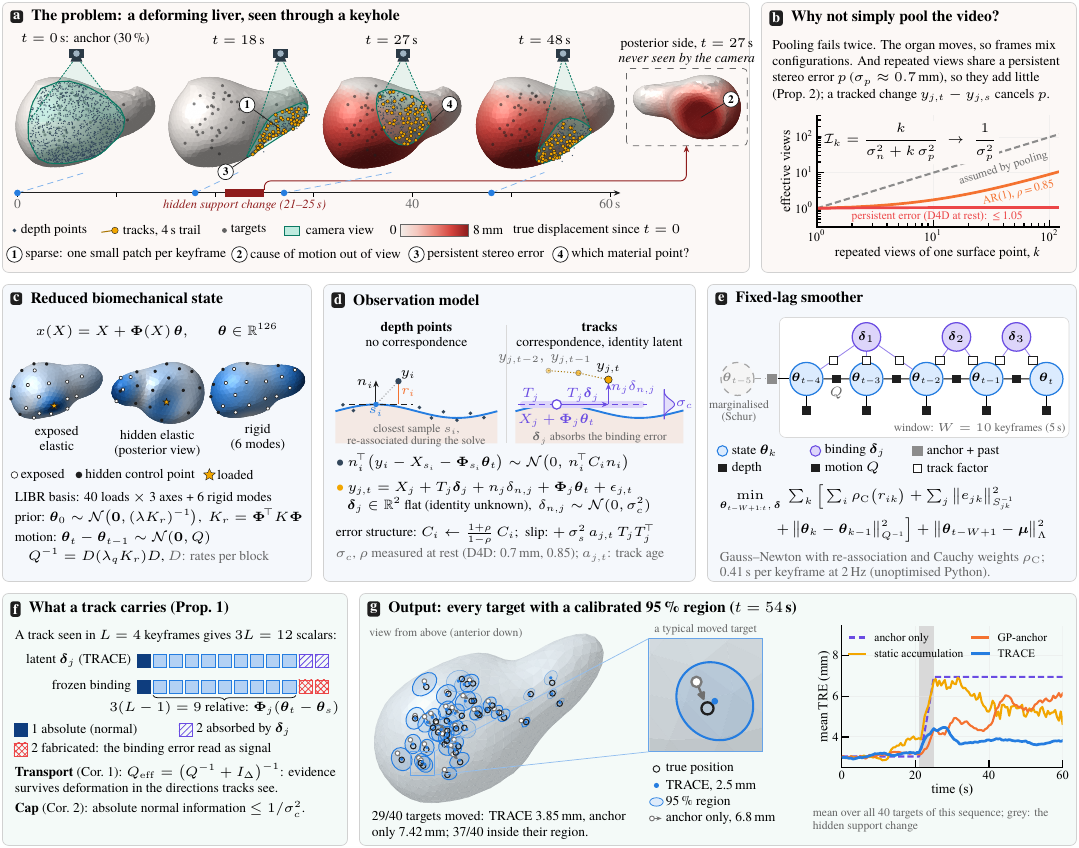}
\caption{Problem and method on one simulated sequence (test sequence of scenario S2 at 10\,\% coverage whose
gain over GP-anchor is the median of the 16 such sequences). (a) After an anchor registration from 30\,\% of
the anterior surface, the camera sees one small patch per keyframe, with stereo depth points and tracked
points, while a hidden support change at 21--25\,s deforms the liver from its posterior side; colour is the
true displacement since the anchor. The four difficulties are marked 1--4. (b) Repeated views of one surface
point share a persistent stereo error, so their information saturates at $1/\sigma_p^2$
(Proposition~\ref{prop:persist}); the curves use the error structure measured on D4D at rest. (c) The state is
a reduced biomechanical basis of elastic responses to surface loads at exposed and hidden control points, plus
six rigid modes, with an elastic prior on the anchor state and a Gauss--Markov motion prior. (d) Depth points
give point-to-plane factors with re-associated correspondences. A track is bound to the surface once; its
latent offset, flat in the tangent plane and Gaussian along the normal, absorbs the binding error. (e) TRACE
solves a fixed-lag MAP problem over the last $W$ keyframes and the bindings alive in the window; states that
leave are marginalised into a Gaussian prior. (f) Of the $3L$ scalars a track gives, a latent binding keeps one
absolute and $3(L-1)$ relative constraints, whereas a frozen binding reads the two tangential components of its
binding error as signal (Proposition~\ref{prop:track}). (g) TRACE at 54\,s, from above: true targets
(rings), estimates (dots) with split-conformal 95\,\% regions, arrows from the anchor-only estimate to the true
position; right, the mean target registration error over time.}
\label{fig:method}
\end{figure*}

\IEEEPARstart{I}{n} laparoscopic liver surgery, tumours and vessels are known from pre-operative imaging.
Bringing them into the surgeon's view requires registering the pre-operative model to an organ of which only
a small part of the anterior surface is seen at a time, and which deforms under insufflation, mobilisation,
packing, manipulation and breathing. Elastic registration from such sparse surface data has matured to a
common benchmark \cite{heiselman2024}. Linearised iterative boundary reconstruction
\cite{heiselman2020}, regularised Kelvinlets \cite{ringel2024} and learned biomechanical models
\cite{pfeiffer2020} all register one acquisition of surface data: a snapshot. How well a snapshot can do is
bounded by how much of the deformation its data constrain \cite{heiselman2021}.

A laparoscope, however, delivers a sequence: stereo depth in every frame, and surface points that can be
tracked from frame to frame (Fig.~\ref{fig:method}a). Pooling the sequence seems the obvious remedy for
sparsity, but it fails in two ways (Fig.~\ref{fig:method}b). The organ moves during acquisition, so pooled data mix configurations. And repeated stereo
observations of the same tissue share persistent errors, so they are worth far less than their count
suggests. Tracked points carry exactly the information that pooling lacks, namely how the surface moved
between frames, but which material point of the pre-operative model a track follows is itself uncertain.

We cast sequential registration as fixed-lag smoothing over a reduced biomechanical state, in which the
material identity of every tracked point is a latent variable (Fig.~\ref{fig:method}c--g). We then ask, in pre-registered tests, when the
biomechanical model is actually needed. The question matters because a much simpler alternative exists:
interpolating the tracked motion itself, without mechanics. To our knowledge, sequential registration
methods have not been evaluated against it.

Our contributions are:
\begin{enumerate}
\item TRACE, a fixed-lag smoother that jointly estimates a reduced elastic state and latent bindings of
tracked surface points, fusing correspondence-free depth with correspondence-bearing tracks.
\item An analysis of what tracks contribute (Proposition~\ref{prop:track}) and of the limit of pooling
repeated surface data (Proposition~\ref{prop:persist}), with testable predictions.
\item Measurements of the error structure of real stereo depth and of real optical-flow tracking, and an
observation model that accounts for it.
\item A validation in which every method change was tested in a pre-registered simulation study on unseen
seeds, negative outcomes included. It asks directly whether the biomechanical model is needed, against
mechanics-free interpolation of the same tracks tuned in its favour. It finds that the model is needed on
targets that move, above all when the cause of the motion is hidden from the camera, and it replicates this
finding on a second organ geometry with nothing re-tuned. Real manipulation video with held-out tests and
calibrated per-target uncertainty complement it.
\end{enumerate}

\section{Related Work}
\emph{Sparse-data biomechanical registration.} Model-based correction of liver deformation from sparse
intra-operative surface data reconstructs the unknown boundary conditions of an elastic model, either
through a reduced basis of boundary responses \cite{heiselman2020} or through closed-form regularised
Kelvinlet solutions \cite{ringel2024}. Learned models trained on simulated deformations are an alternative
\cite{pfeiffer2020}. The Sparse Data Challenge compared these approaches on a common phantom with clinical
stylus patterns \cite{heiselman2024}, and strain-energy decay explains how registration accuracy depends on
where the data lie \cite{heiselman2021}. These methods register one acquisition at a time. Our reduced state
follows the basis of \cite{heiselman2020}.

\emph{Temporal registration in laparoscopy.} Real-time finite-element models have been driven by tracked
image features \cite{haouchine2013,plantefeve2016}, by stereo depth \cite{reichard2017} and by sparse
correspondences under large deformation \cite{peterlik2018}. Dense deformable organ tracking follows the
visible surface \cite{collins2016}; reduced-order Kalman filtering estimates the boundary conditions of a
liver simulation over time \cite{nikolaev2020}; and markerless non-rigid registration has reached open liver
surgery \cite{golse2021}. These methods either freeze the material identity of a tracked point at its first
observation, or use depth without correspondences. Combining several non-rigidly related views has shown no
clear benefit for 3D--2D registration \cite{espinel2022}. Deformable SLAM \cite{lamarca2021,rodriguez2024}
reconstructs the visible surface as it deforms, but not the organ interior, and has no pre-operative model.
Learned point trackers follow surface points over long clips and through occlusion \cite{karaev2024}. TRACE
is a back end that takes tracks as given, so such a tracker can replace the optical flow used here.

\emph{Estimation tools.} Fixed-lag smoothing with marginalisation of old states is standard in visual--inertial
odometry \cite{dongsi2011,leutenegger2015}. Latent correspondences under a biomechanical prior have been used
for surface registration in prostate interventions \cite{khallaghi2015}. Our mechanics-free baselines are
Gaussian-process interpolations \cite{rasmussen2006}. We calibrate with split-conformal
prediction \cite{angelopoulos2023} and pre-register our evaluation \cite{nosek2018}.

\section{Method}
\subsection{Reduced biomechanical state}
The pre-operative liver is a tetrahedral mesh with reference surface samples $X$. Its deformed configuration
is $x(X)=X+\Phib(X)\bth$, where $\bth\in\mathbb{R}^m$ holds the coefficients of a reduced basis: six rigid
modes and inertia-relief elastic modes driven from control points on the surface, grouped into modes driven
by exposed and by hidden surface regions \cite{heiselman2020} (Fig.~\ref{fig:method}c). The reduced stiffness is $K_r=\Phib^\top
K\Phib$. The elastic prior is $\bth_0\sim\mathcal N(0,(\lambda K_r)^{-1})$, with a separate prior of standard
deviation $\sigma_r$ on the rigid modes. Every method uses the same $\lambda$, chosen by a single rule: the
value that minimises single-frame registration error on the anchor frames of the training sequences
($\lambda=10^{-2}$ under the realistic error model).

\subsection{Observations}
Fig.~\ref{fig:method}d summarises the two observation types.

\emph{Depth.} At keyframe $t$, stereo gives points $y_i$ with covariance $C_i$, whose lateral and axial terms
grow with depth. Each point is associated with its closest surface sample $s_i$ under the current estimate
and contributes a point-to-plane factor
\begin{equation}
 n_i^\top\big(y_i - X_{s_i} - \Phib_{s_i}\bth_t\big)\sim\mathcal N(0,\,n_i^\top C_i n_i),
\end{equation}
with a Cauchy robust weight. Associations are recomputed when the surface moves by more than 0.4\,mm.

\emph{Tracks.} A tracked point $j$ observed at $y_{j,t}$ is bound at its first observation to the surface
sample $X_j$ under the then-current estimate, with unit normal $n_j$ and tangent basis
$T_j\in\mathbb R^{3\times2}$. Its observation model is
\begin{equation}
 y_{j,t}=X_j+T_j\bdl_j+\Phib_j\bth_t+\epsilon_{j,t},
\end{equation}
where the latent tangential binding offset $\bdl_j\in\mathbb R^2$ absorbs the error of the first binding,
that is, the unknown material identity, and the constant tangential part of the tracker's own error. It has
a flat prior. A frozen binding sets $\bdl_j\equiv0$.

\emph{Persistence-aware binding.} A tangential offset leaves each track one absolute normal degree of
freedom, which carries the persistent depth error at the track's pixel (Section~\ref{sec:theory}). We
therefore extend the offset by a normal component,
\begin{equation}
 y_{j,t}=X_j+T_j\bdl_j+n_j\delta_{n,j}+\Phib_j\bth_t+\epsilon_{j,t},
\end{equation}
with a Gaussian prior $\delta_{n,j}\sim\mathcal N(0,\sigma_c^2)$. Here $\sigma_c$ is the magnitude of the
non-decaying persistent depth error, measured at rest ($\sigma_c=0.7$\,mm). A track's absolute normal information is thus capped at $1/\sigma_c^2$ instead of
growing with its length (Corollary~\ref{cor:persist}). The tangential binding is the limit $\sigma_c\to0$.

\emph{Error structure.} Real stereo errors repeat from frame to frame, and real optical-flow tracks have
almost no frame-to-frame jitter (Section~\ref{sec:errstruct}). Estimators that accumulate frames therefore
use three corrections. They multiply the per-frame depth covariance by $(1+\rho)/(1-\rho)$, the AR(1)
effective-sample-size factor, where $\rho$ is the frame-to-frame correlation of the depth error measured at
rest. They model a track's error as a small lateral jitter plus an axial component as correlated as the
depth. And they add tracker slip, a tangential random walk of rate $\sigma_s$, through its marginal
$\sigma_s^2\,a_{j,t}\,T_jT_j^\top$, where $a_{j,t}$ is the track's age in keyframes. Single-frame methods use
the marginal per-frame error. A track used without its correspondence is treated as a depth point.

\subsection{Temporal prior and fixed-lag smoothing}\label{sec:prior}
The state follows a Gauss--Markov chain, $\bth_t-\bth_{t-1}\sim\mathcal N(0,Q)$ with
$Q^{-1}=D(\lambda_q K_r)D$, where $D$ scales the hidden, exposed and rigid blocks by $1/q_h$, $1/q_e$ and
$1/q_r$. This keeps the shape of the elastic prior and makes the regularisation independent of the window
length. The motion prior has its own scale $\lambda_q$ ($3\cdot10^{-3}$), so that re-tuning the
registration prior $\lambda$ does not silently change the dynamics.

\emph{Restoring prior (TRACE-R).} A random walk keeps whatever the data stop constraining. TRACE-R writes
$\bth_t=\boldsymbol\eta_t+\boldsymbol\xi_t$: a rest state, $\boldsymbol\eta_t-\boldsymbol\eta_{t-1}\sim\mathcal
N(0,0.3^2Q)$, plus an Ornstein--Uhlenbeck transient with covariance $20Q$ that decays with time constant 5\,s
\supp{Section~S5}.

The maximum a posteriori estimate over the last $W$ keyframes and all bindings alive in the window is found
by Gauss--Newton with re-association and robust re-weighting. A keyframe leaving the window is
marginalised by a Schur complement, together with the bindings no longer observed, keeping their information
about the remaining states (Fig.~\ref{fig:method}e).

\subsection{Abrupt hidden changes (optional module)}
At every new transition, Bayesian model selection compares the nominal $Q$ with block-inflated alternatives
(hidden, exposed, rigid, all) by their marginal likelihood. The data-fit term is divided by a temperature
$\tau$, a generalised Bayes posterior for a misspecified model \cite{grunwald2017}; the Occam terms are
unchanged. The module is meant for data without tracks, where inflating $Q$ is the only way to forget a
change. With tracks it is not needed, because deformation that tracks see needs no inflation
(Corollary~\ref{cor:transport}), and it is harmful, because every inflation discards evidence. On
development sequences with tracks it fired on blocks that had not changed, never on the real hidden change,
and raised the mean TRE by up to 0.8\,mm; in confirmation v1 it was 0.10\,mm worse than the fixed $Q$
($p=0.04$; \suppin{Section~S3}). It is therefore off by
default and is used only on the phantom data, which have no video; all other experiments use the fixed $Q$.

\subsection{Calibrated per-target uncertainty}
The covariance of target $k$ is $\Phib_k\Sigma_t\Phib_k^\top$. Because it reflects observation noise but not
model error, its scale is set by split-conformal calibration \cite{angelopoulos2023}: $\kappa_{95}$ is the
95\,\% quantile of the normalised estimation error squared (NEES) on training sequences, divided by
$\chi^2_3(0.95)$ (Fig.~\ref{fig:method}g).

\section{Theory}\label{sec:theory}
We analyse the linearised model to state what tracks can and cannot contribute. The results guide the
design above and yield predictions that the experiments test.

\begin{proposition}[Information content of a track]\label{prop:track}
Consider a track observed in $L$ keyframes with a flat binding prior, under the linearised model. After
elimination of $\bdl_j$, its $3L$ scalar observations carry one absolute degree of freedom (the normal
offset at one reference time) and $3(L-1)$ relative degrees of freedom: full three-dimensional information
on $\Phib_j(\bth_t-\bth_s)$. A frozen binding instead claims rank-three absolute information, two of whose
dimensions are fabricated.
\end{proposition}
\begin{proof}[Proof sketch]
Stack the track's residuals. The Schur complement of $\bdl_j$ projects the common-mode block on
$I-T_jT_j^\top=n_jn_j^\top$, of rank one; the difference blocks are untouched. A numerical check on the
reduced model ($m=126$; $L=2,5,10$; isotropic and anisotropic noise; five surface points) reproduces the
ranks $3L-2$, $1$ and $3(L-1)$, and the two fabricated dimensions of a frozen binding, with relative error
below $10^{-14}$. The same check confirms Corollaries~\ref{cor:transport} and~\ref{cor:persist} and
Proposition~\ref{prop:persist} to below $10^{-12}$. Full proofs of all four results, for any positive
definite observation covariance, and the numerical check are in \suppin{Sections~S1
and~S2}.
\end{proof}

\begin{corollary}[Transport]\label{cor:transport}
Tracks alive across a transition observe the increment with information $I_\Delta$. The effective process
noise becomes $Q_{\mathrm{eff}}=(Q^{-1}+I_\Delta)^{-1}$, so accumulated evidence survives deformation in the
directions tracks observe and is lost elsewhere.
\end{corollary}

\begin{proposition}[Persistent observation error]\label{prop:persist}
Let a static quantity be observed $k$ times with error $e_t$. If $e_t=p+n_t$, with persistent $p$ of variance
$\sigma_p^2$ and independent $n_t$ of variance $\sigma_n^2$, the information is
$k/(\sigma_n^2+k\sigma_p^2)\to1/\sigma_p^2$. If $e_t$ is stationary AR(1) with variance $\sigma^2$ and lag-one
correlation $\rho$, it is $\big(2+(k-2)(1-\rho)\big)/\big(\sigma^2(1+\rho)\big)$, which grows at the rate
$(1-\rho)/(1+\rho)$ of the independent case. A tracked change $y_{j,t}-y_{j,s}$ cancels $p$ and the binding
offset; its information does not saturate.
\end{proposition}
\begin{proof}
Computation of $\mathbf 1^\top C^{-1}\mathbf 1$ for $C=\sigma_n^2I+\sigma_p^2\mathbf 1\mathbf 1^\top$
(Sherman--Morrison) and for the AR(1) precision.
\end{proof}

\begin{corollary}[Persistence-aware binding]\label{cor:persist}
A two-dimensional binding leaves each track one absolute normal degree of freedom, read from the depth map.
Its information grows linearly with track length, but it carries the persistent error of the track's pixel;
together with depth, it can outweigh a one-time initial anchor and shift the whole trajectory, while the
relative constraints stay satisfied. With a three-dimensional offset whose normal component has prior
variance $\sigma_c^2$, the track's absolute normal information is bounded by $1/\sigma_c^2$, while its
$3(L-1)$ relative degrees of freedom are unchanged.
\end{corollary}

\emph{Predictions.} The analysis predicts that
\begin{itemize}
\item[P1)] on static scenes tracks add nothing, and TRACE equals static accumulation;
\item[P2)] under deformation that tracks see, TRACE beats both a version without tracks and pooling, with a
gap that grows as coverage falls;
\item[P3)] hidden changes outside the tracked region gain little;
\item[P4)] frozen bindings keep birth errors and are overconfident;
\item[P5)] independent-weight pooling over-fits persistent error.
\end{itemize}

\section{Experiments}
\subsection{Simulation}
\emph{Ground truth.} A heterogeneous, compressible neo-Hookean finite-element model of a liver-like organ is
solved quasi-statically under prescribed boundary displacements. It differs from the estimator in mesh,
material model and type of boundary condition, so that the estimator never shares the generator's model and
no inverse crime is committed \cite{kaipio2007}.

\emph{Second anatomy.} To test whether the results depend on this analytic shape, confirmation v6
repeats the simulation on the SDC phantom liver \cite{heiselman2024}, a silicone liver moulded from a
patient liver ($253\times118\times193$\,mm; Section~\ref{sec:anatomy}); v7 uses both shapes. Its surface is placed in the same
anatomical frame using the challenge's stylus patterns, so every scenario definition applies unchanged:
anterior is the mean normal under the anterior patterns, and left points from the right to the left
inferior ridge. The ground-truth and estimator meshes are remeshed from its surface at the resolutions used
for the analytic shape. The targets of each sequence are 40 of its CT bead locations at least 8\,mm below
the surface.

\begin{figure*}[t]
\centering
\includegraphics[width=\textwidth]{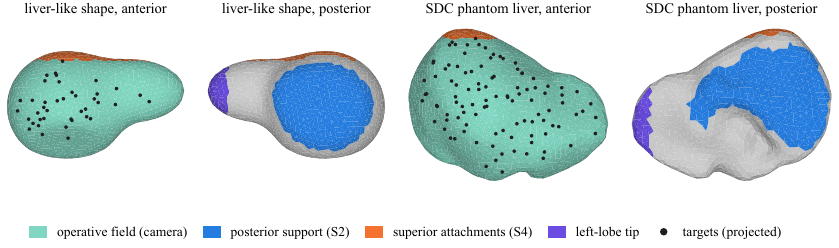}
\caption{Simulated organ geometries (ground-truth meshes): the liver-like analytic shape of confirmations
v1--v5 and the SDC phantom liver of v6 (v7 used both), seen from anterior and from posterior. Colours mark the operative
field that the camera sweeps, the posterior support moved in S2, the superior attachments moved in S4, and
the left-lobe tip retracted in the initial state. Dots are targets, projected: one sequence's 40 for the
analytic shape, and the 103 beads at least 8\,mm deep for the phantom, of which each sequence draws 40.}
\label{fig:setup}
\end{figure*}

\emph{Scenarios.} Each sequence lasts 60\,s with keyframes at 2\,Hz and 40 internal targets, while the
camera sweeps the anterior surface (Fig.~\ref{fig:setup}). There are five scenarios:
\begin{itemize}
\IEEEsetlabelwidth{S3a)}
\item[S1)] static: nothing moves;
\item[S2)] hidden support event: an 8--12\,mm packing bump on the posterior surface, out of view, appears at
35\,\% of the sequence and persists;
\item[S3)] manipulation: repeated lifts of a 15\,mm surface patch where the camera is looking, each held for
12\,s and released, after which the tissue returns to rest;
\item[S3a)] the same tissue motion, with the camera held on the instrument while it holds tissue;
\item[S4)] breathing: the superior attachments move 5--8\,mm with a period of 3.5--4.5\,s.
\end{itemize}
Surface coverage per keyframe is 5, 10 or 20\,\%.

\emph{Observation errors} follow the real-data measurements of Section~\ref{sec:errstruct}. Depth has
persistent error fields attached to the tissue and to the image in addition to its per-frame noise. Tracks
have jitter, slow slip and occasional gross slips.

\emph{Implementation details.} The ground-truth meshes have about 3000 surface triangles and tetrahedra of
at most 150\,mm$^3$. The Young's modulus is drawn per sequence between 3 and 6\,kPa, modulated by a smooth
log-normal field (25\,\%) and tripled in a tube around the hilum; the Poisson ratio is 0.46. The static
equilibria are found by projected Newton iterations. The estimator meshes are coarser (1600 triangles,
350\,mm$^3$) and tetrahedralised independently, with homogeneous linear elasticity ($E=5$\,kPa,
$\nu=0.45$). The reduced basis has 40 surface control points with three modes each plus six rigid modes
($m=126$); $\sigma_r=20$\,mm. The anchor registration uses a first acquisition covering 30\,\% of the
surface. Every keyframe then gives 300 depth points and up to 60 tracks. Track lifetimes are exponential
with a mean of 15\,s, and 3\,\% of tracks undergo a gross slip of 5\,mm. TRACE uses a window of $W=10$
keyframes (5\,s), process noise $q_h=0.01$ and $q_e=0.03$ (fractions of the elastic prior) and
$q_r=0.1$\,mm per keyframe. Gauss--Newton runs up to five iterations per keyframe (30 for the first),
stopping when the state changes by less than 0.05\,mm, with a Cauchy scale of 3 on normalised residuals.
In simulation, $\rho=0.44$, measured on static training sequences at the keyframe rate. It is lower than on
real video because the simulated independent error is larger and the image-attached error moves with the
camera. Track jitter is 0.1\,mm, slip $\sigma_s=0.05$\,mm per $\sqrt{\text{keyframe}}$ and
$\sigma_c=0.7$\,mm. The code uses Python, NumPy and SciPy.

\emph{Confirmatory protocol.} Every method change was tested in a pre-registered confirmation. Each protocol
fixed the method, the hypotheses, the tests and the predictions in a commit before the run. Each test used
seeds that had never been generated before, and each test set became development data afterwards. The
endpoints are the target registration error (TRE) on targets displaced more than 3\,mm since the anchor
(``moved''), the time-averaged TRE over all targets, and the TRE on targets displaced less than 1\,mm
(``static''). Tests are paired one-sided Wilcoxon signed-rank tests over sequences, with Holm correction
\cite{holm1979} across co-primary endpoints. There were seven confirmations: v1 with independent errors
(seeds 4--6); v2 with realistic errors (seeds 7--9); v3 with persistence-aware binding (seeds 10--12); v4 with
an attached-organ basis (seeds 13--15); v5, mechanics against mechanics-free interpolation (seeds 16--31, 240
sequences); v6, the v5 comparison repeated on the phantom liver with nothing re-tuned (seeds 32--47, 240
sequences); and v7, a restoring motion prior on both geometries (seeds 48--63, 480 sequences). Failed
predictions are reported with the confirmed ones.

\subsection{Real data}
\emph{Sparse Data Challenge phantom (SDC)} \cite{heiselman2024}. A silicone liver moulded from a patient
liver carries 159 CT-localised beads as internal targets. Surgical packing under the posterior surface
produces four states, a real hidden support change, and each state has 28 clinical stylus patterns of the
anterior surface. There is no video, so tracks cannot be tested. SDC instead tests sequential accumulation,
and recovery after a real hidden change, against real internal targets. The rigid pose is held at the
challenge's optimal rigid fit, so that only the non-rigid part is judged, and $\lambda$ is tuned with the
per-frame method on the challenge's four tuning sets, which no evaluation sequence uses.

\emph{D4D porcine cadaver video} \cite{docea2026,docea2025}. Calibrated stereo endoscopy with optically
tracked camera poses records grasper manipulation of the liver, with structured-light scans at the start and
end of every manipulation segment. The ground truth consists of material points from texture matches
between scans, chained through consecutive scans so that they follow the deformation; error is absolute,
against the reference scan. Specimen 1 is development data. Specimens 2--3, and then 4--5, were held out in
two pre-registered tests.

\emph{STIR in-vivo video} \cite{schmidt2024}. Infrared tattoos, invisible to the tracker, give the drift and
slip of real optical-flow tracks.

\subsection{Baselines}
Every method shares the reduced model, $\lambda$ and the per-frame inputs. B1 is a per-frame snapshot. B3 is
static accumulation, pooling all data, with correlation-aware weights; its independent-weight variant is
also reported, as is windowed pooling (B3-w$N$, the last $N$ keyframes). Forward propagation with frozen
bindings represents the feature-driven temporal methods. The ablations are TRACE without tracks and TRACE
with frozen bindings. Anchor only holds the anchor registration fixed. Learned registration networks
\cite{pfeiffer2020} also register one acquisition: they could replace the shared snapshot,
not the sequential fusion, so they are not compared.

To ask whether the biomechanical model is needed at all, two mechanics-free track interpolations start from
the same anchor registration. They interpolate the tracked points' displacements to the targets with a
Gaussian process \cite{rasmussen2006}: a squared-exponential kernel plus a random translation, the same
track error model as TRACE, and Cauchy re-weighting. They use no mechanics and no depth after the anchor.
GP-anchor binds each track to the anchor surface; GP carries a new track through the current interpolated
field. Their hyperparameters (length scale, amplitude, translation) were selected on all development
sequences, in the baselines' favour: a length scale of 80\,mm, an amplitude of 0.5\,mm and a translation
scale of 100\,mm (GP-anchor) or 2\,mm (GP).

\section{Results}
\subsection{Error structure of real observations}\label{sec:errstruct}
On D4D at rest, after the initial rigid alignment, the smooth persistent depth error has an RMS of
0.66--0.75\,mm, the frame-to-frame variation is 0.16\,mm per surface cell, and the frame-to-frame correlation
is $\rho=0.85$--$0.88$ at 5\,Hz. Optical flow (pyramidal Lucas--Kanade \cite{bouguet2000} with a
forward-backward check) has a one-way error of 0.01\,px per step. On 60 STIR sequences, the end-point error
does not grow with clip length (log-log slope $-0.00$, 95\,\% CI $[-0.36,0.20]$), and the slip is at most
0.1\,mm/$\sqrt{\mathrm s}$. Real depth errors are thus mostly persistent, track increments nearly
exact: the regime of Proposition~\ref{prop:persist}.

\subsection{Simulation}\label{sec:simres}
\emph{Against pooling (v1--v3, v5, v6).} In every confirmation TRACE beat static accumulation on moved
targets: by $-1.44$\,mm in v1, $-1.28$\,mm with realistic errors in v2 (34/36 sequences, Holm
$p=2\cdot10^{-8}$), $-1.30$\,mm in v3, $-0.83$\,mm in v5 (139/186, $p=4\cdot10^{-12}$) and
$-1.11$\,mm on the phantom liver in v6 (158/192, $p=7\cdot10^{-22}$). On time-averaged error it was
non-inferior in v2 ($+0.07$\,mm, margin 0.3\,mm), level in v5 ($-0.04$\,mm) and better in v6 ($-0.10$\,mm,
$p=0.005$).

\emph{Ablations (v2).} Against frozen bindings, TRACE gained $-0.96$\,mm on moved targets. Against TRACE
without tracks it gained $-0.94$\,mm, most for in-view manipulation ($-2.14$\,mm). Correlation-aware pooling
beat independent-weight pooling by 0.44\,mm (42/45), as P5 predicts. Persistence-aware binding was
equivalent to the two-dimensional binding in simulation (v3, $-0.09$\,mm, not significant); it is meant for
real video.

\emph{A rejected variant (v4).} An attached-organ basis, better on 15 development sequences, failed all three
predictions ($+0.91$\,mm against GP-anchor on moved targets). The same test confirmed the anchor-frame
registration prior ($-0.21$\,mm time-averaged against $\lambda=3\cdot10^{-3}$), as did v5 ($-0.30$\,mm).

\begin{table}[t]
\caption{Confirmations v5 (liver-like shape, seeds 16--31), v6 (phantom liver, seeds 32--47, nothing
re-tuned) and v7 (restoring prior TRACE-R, seeds 48--63, both geometries): TRE (mm), 240 unseen sequences per
block. Moved: targets displaced $>3$\,mm since the anchor; static: $<1$\,mm. Scenario columns are moved
targets.}
\label{tab:v5}
\centering\footnotesize
\setlength{\tabcolsep}{3pt}
\begin{tabular}{lccccccc}
\toprule
Method & Time-avg & Moved & Static & S2 & S3 & S3a & S4 \\
\midrule
\multicolumn{8}{l}{\emph{v5, liver-like shape}} \\
Anchor only & 4.31 & 5.96 & 3.89 & 7.02 & 5.52 & 5.52 & 5.73 \\
Static accumulation & 4.05 & 5.01 & \textbf{3.85} & 5.78 & 4.77 & 4.92 & 4.56 \\
GP interpolation & 4.10 & 4.54 & 4.03 & 4.90 & 4.70 & 4.64 & 3.94 \\
GP-anchor & 4.05 & 4.67 & 3.97 & 5.34 & 4.82 & 4.38 & 4.14 \\
TRACE & \textbf{4.01} & \textbf{4.19} & 4.01 & \textbf{4.39} & \textbf{4.31} & \textbf{4.37} & \textbf{3.70} \\
\midrule
\multicolumn{8}{l}{\emph{v6, phantom liver}} \\
Anchor only & 3.31 & 4.73 & \textbf{3.18} & 6.12 & 4.66 & 4.66 & 3.49 \\
Static accumulation & 3.26 & 4.10 & 3.22 & 4.77 & 4.00 & 4.36 & 3.26 \\
GP interpolation & 3.38 & 3.23 & 3.49 & 4.09 & 2.97 & \textbf{2.90} & 2.97 \\
GP-anchor & 3.26 & 3.51 & 3.32 & 4.70 & 3.52 & 2.95 & \textbf{2.86} \\
TRACE & \textbf{3.16} & \textbf{2.99} & 3.27 & \textbf{3.26} & \textbf{2.74} & \textbf{2.90} & 3.06 \\
\midrule
\multicolumn{8}{l}{\emph{v7, liver-like shape}} \\
Anchor only & 4.42 & 5.52 & 4.11 & 6.93 & 4.88 & 4.88 & 5.39 \\
GP interpolation & 4.26 & 4.07 & 4.29 & 4.74 & 3.85 & 3.71 & 3.97 \\
GP-anchor & 4.21 & 4.31 & 4.19 & 5.32 & 4.24 & \textbf{3.59} & 4.08 \\
TRACE & 3.99 & 3.89 & 4.03 & 4.30 & 3.86 & 3.98 & 3.42 \\
TRACE-R & \textbf{3.86} & \textbf{3.71} & \textbf{3.91} & \textbf{4.26} & \textbf{3.62} & 3.64 & \textbf{3.34} \\
\midrule
\multicolumn{8}{l}{\emph{v7, phantom liver}} \\
Anchor only & 3.31 & 4.93 & 3.20 & 5.56 & 4.97 & 4.97 & 4.21 \\
GP interpolation & 3.37 & 3.26 & 3.52 & 3.52 & 3.31 & 2.96 & 3.25 \\
GP-anchor & 3.23 & 3.49 & 3.34 & 4.01 & 3.72 & 2.90 & 3.35 \\
TRACE & 3.04 & 2.91 & 3.16 & \textbf{2.91} & 2.68 & 2.85 & 3.18 \\
TRACE-R & \textbf{2.93} & \textbf{2.86} & \textbf{3.04} & 2.97 & \textbf{2.61} & \textbf{2.72} & \textbf{3.13} \\
\bottomrule
\end{tabular}
\end{table}

\begin{figure}[t]
\centering
\includegraphics[width=\columnwidth]{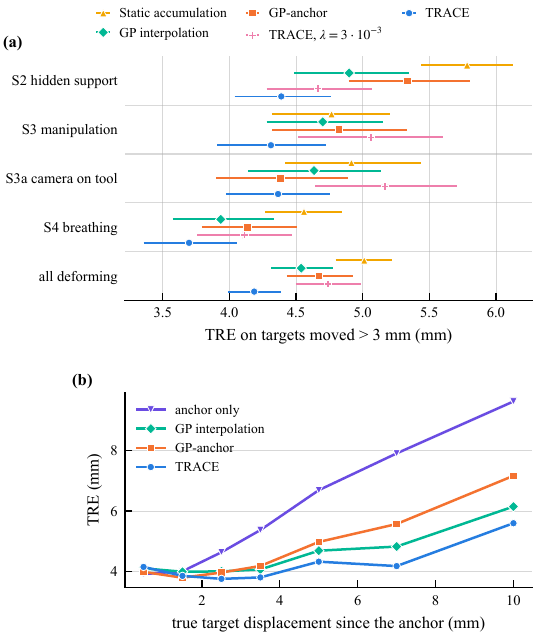}
\caption{Confirmation v5 (240 unseen sequences). (a) TRE on targets moved $>3$\,mm, by scenario: mean over
sequences with 95\,\% sequence-bootstrap intervals. (b) TRE against the true displacement of the target
since the anchor, pooled over the deforming scenarios. TRACE, $\lambda=3\cdot10^{-3}$: a fixed registration
prior in place of the anchor-frame value.}
\label{fig:v5}
\end{figure}

\emph{Is the biomechanical model needed? (v5).} The mechanics-free GP interpolations of the same tracks are
the strongest baselines. Their hyperparameters were re-selected on all 60 development sequences in their
favour, with the grid extended until the optimum was interior or flat. The two variants were tied on
development data, so each co-primary claim had to hold against both: an intersection--union test
\cite{berger1982} whose $p$ is the larger of the two one-sided $p$-values. Table~\ref{tab:v5} and
Fig.~\ref{fig:v5} show the results on 240 sequences (16 unseen seeds $\times$ 5 scenarios $\times$ 3
coverages). On moved targets, the first co-primary claim was confirmed: TRACE was better by $-0.35$\,mm
against GP (122/186 sequences) and by $-0.49$\,mm against GP-anchor (126/186), Holm $p=1.5\cdot10^{-5}$. On
moved targets under the hidden support event, the second was confirmed: $-0.51$\,mm (39/48) and
$-0.95$\,mm (44/48), Holm $p=3.6\cdot10^{-7}$. The third, on time-averaged error, failed: $-0.08$\,mm against
GP ($p=0.003$) but only $-0.04$\,mm against GP-anchor ($p=0.06$).

The gain grows with how far a target moved (Fig.~\ref{fig:v5}b; post hoc). Against GP-anchor it is
$-0.21$\,mm for targets displaced 2--3\,mm, $-0.48$ for 3--5\,mm, $-1.06$ for 5--8\,mm and $-1.56$ above
8\,mm, against GP $-0.47$ at 5--8\,mm; the 95\,\% sequence-bootstrap intervals exclude zero. By scenario, TRACE leads both interpolations on moved targets in
S2 and S4. In S3 it is ahead in the mean ($-0.39$ and $-0.51$\,mm) but in only 28 and 25 of 45 sequences,
so it is not distinguishable from either. In S3a, where the camera follows the instrument and
the tracks see a smooth motion, GP-anchor is as good ($-0.02$\,mm, GP-anchor better in 26/45), as was
predicted.

\emph{Static targets.} 69\,\% of all target-frames are static, so the time average is mostly a static
endpoint, where a sequential method can only lose. The pre-registered non-inferiority against the anchor
alone failed ($+0.12$\,mm, margin $0.1$\,mm). A post hoc breakdown locates the cost. It is confined to
repeated transient manipulation (S3, S3a), and it accumulates: the static-target error rises above that of
the anchor alone by $+0.01$\,mm in the first fifth of the sequence and by $+0.77$\,mm in the last. In S1, S2
and S4, TRACE is level with or better than the anchor alone on static targets throughout (for a remedy, see
Section~\ref{sec:v7}).

\begin{figure*}[t]
\centering
\includegraphics[width=\textwidth]{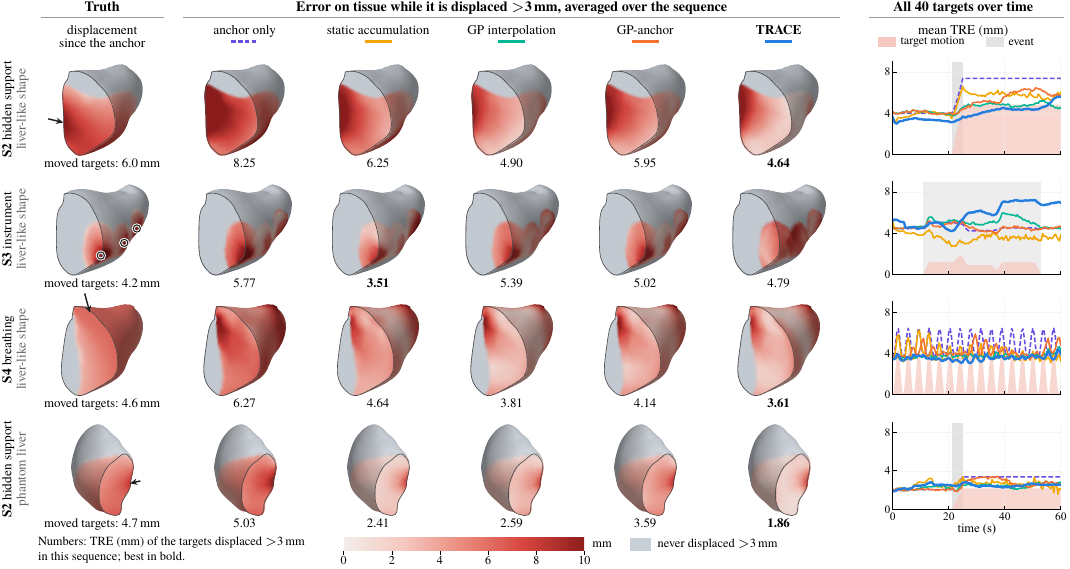}
\caption{Where the error lies, one test sequence per row: S2, S3 and S4 on the liver-like shape, S2 on the
phantom liver (bottom). Each is the 10\,\% coverage sequence whose moved-target gain of TRACE over the better
interpolation is closest to its scenario's median; none was chosen for its appearance. The organ is shown in its
anchor-time shape, cut sagittally (outline). Each ground-truth mesh point is coloured by its true displacement
since the anchor (first column) or by a method's error, averaged over the keyframes in which it was displaced
by more than 3\,mm: the dense counterpart of the moved-target endpoint. Grey: never displaced that far. Arrows:
push of the hidden support or the diaphragm; circles: instrument contacts. Below the maps: TRE of the targets
displaced by more than 3\,mm (mm; best in bold). Right: mean TRE of all 40 targets over time. The S3 sequence
has the largest drift of its 16.}
\label{fig:results}
\end{figure*}

\emph{Where the error lies.} Simulation gives the true displacement everywhere, so Fig.~\ref{fig:results}
maps each method's error over the whole organ on one representative sequence per scenario. Under the hidden
support change (top row), the error of the anchor alone follows the true displacement. Static accumulation
removes little of it (7.1 to 6.4\,mm over the moved tissue), because it pools frames from before and after
the change. For every method the error grows from the anterior surface, which the camera sees, to the
posterior surface, which nothing sees. TRACE has the lowest error in every region of this sequence: 2.4\,mm on the moved anterior surface (best other method, GP, 3.9\,mm), 4.0\,mm in
the interior (5.0\,mm) and 6.7\,mm on the posterior surface (7.2\,mm). On the
phantom liver (bottom row), TRACE and static accumulation are level on the anterior surface (2.1 and
2.0\,mm), and TRACE is lowest in the interior (2.0 against 2.3\,mm) and on the posterior side (2.7 against
2.9\,mm). Under breathing, GP is slightly better on the tracked surface (3.9 against 4.2\,mm), and TRACE in the
interior and posteriorly. The S3 row shows the failure mode above, on the sequence with the largest drift of its
16 (last fifth: 2.5\,mm above the anchor alone over all targets; median of the 16: 0.6\,mm). TRACE's error
rises while the instrument repeatedly lifts and releases the tissue.

\emph{Camera-pose error} (not pre-registered; \suppin{Section~S4}). Per-keyframe pose noise left
TRACE unchanged; a constant hand--eye error ($0.5^\circ$, 1\,mm) raised every method's moved-target error by
0.21--0.33\,mm, TRACE's static error most, and TRACE stayed ahead ($-0.30$ and $-0.46$\,mm).

\subsection{Second anatomy (v6)}\label{sec:anatomy}
The v5 comparison was repeated on the phantom liver (Fig.~\ref{fig:setup}) with everything frozen (methods,
$\lambda$, GP settings, observation model, scenarios, $\kappa_{95}$), under a protocol with predictions and a
power analysis, on 240 sequences of 16 unseen seeds (Table~\ref{tab:v5}). Both co-primary claims were
confirmed: on moved targets $-0.24$\,mm against GP (115/192) and $-0.52$\,mm against GP-anchor (127/192), Holm
$p=1.1\cdot10^{-4}$; under the hidden support event $-0.83$\,mm (44/48) and $-1.44$\,mm (48/48), Holm
$p=3.5\cdot10^{-11}$. The secondary predictions held, except S3 against GP (ahead only in the mean, $p=0.064$).

\begin{figure}[t]
\centering
\includegraphics[width=\columnwidth]{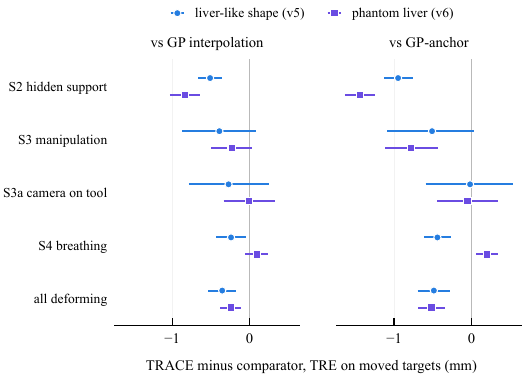}
\caption{Replication on a second anatomy: TRACE minus each mechanics-free interpolation, TRE on targets
displaced $>3$\,mm, by scenario. Shown for the liver-like shape (v5, seeds 16--31) and the phantom liver
(v6, seeds 32--47, nothing re-tuned). Mean over sequences with 95\,\% sequence-bootstrap intervals;
negative values favour TRACE.}
\label{fig:replication}
\end{figure}

Fig.~\ref{fig:replication} compares the two anatomies scenario by scenario. The pattern is the same on both.
Mechanics helps most where the cause of the motion is hidden (S2) or local (S3: $-0.78$\,mm against
GP-anchor, $p=5\cdot10^{-5}$), and interpolation is as good where the camera follows the instrument (S3a).
Breathing is the exception. TRACE led on the analytic shape ($-0.24$ and $-0.44$\,mm), whereas on the
phantom GP-anchor was better ($+0.20$\,mm; two-sided $p=0.01$, uncorrected). We make no claim about
breathing. On both anatomies the moved-target gain grows with coverage; on the phantom, against GP-anchor, it
is $-0.29$\,mm at 5\,\% and $-0.76$\,mm at 20\,\%; at 5--8\,mm displacement it is $-0.73$ and $-1.56$\,mm
against GP and GP-anchor (post hoc). The static drift under transient manipulation also
replicated (S3/S3a: $+0.16$\,mm above the anchor alone in the first fifth, $+0.65$\,mm in the last), and
static non-inferiority was again not shown ($+0.08$\,mm). Only paired differences are comparable across the
geometries, whose targets differ.

\subsection{Restoring motion prior (v7)}\label{sec:v7}
TRACE-R (Section~\ref{sec:prior}) was selected on development data and tested in a third pre-registered
study: 480 sequences on fresh seeds, 240 per geometry, with frozen comparators (Table~\ref{tab:v5}, v7 blocks;
\suppin{Section~S5}). Each co-primary hypothesis had to hold on both geometries; the four
predicted to hold did (Holm $p\le2\cdot10^{-6}$). On static targets TRACE-R beat TRACE by 0.12\,mm on both
(161 and 182 of 240 sequences) and was non-inferior to the anchor alone. On moved targets it was non-inferior
to TRACE and beat GP and GP-anchor by 0.35--0.64\,mm, and by 0.48--1.06\,mm under the hidden support change.
The fifth failed, as predicted: in S3/S3a its static excess over the anchor alone was $+0.10$ and $+0.06$\,mm,
down from TRACE's $+0.33$ and $+0.28$ but not within the margin. On these seeds TRACE itself was not worse than
the anchor alone on static targets overall ($-0.08$ and $-0.04$\,mm), nor was GP-anchor better under breathing
on the phantom: of the v5/v6 failures, only the drift under manipulation replicated. Gross errors (post hoc): of
the moved target-frames, 22 and 10\,\% had an error above 5\,mm with TRACE-R, against 29 and 14\,\% with GP and
33 and 18\,\% with GP-anchor; under the hidden support change, 30 and 10\,\% against 39 and 19\,\% with GP.

\subsection{Real phantom with a hidden change (SDC)}
\emph{Within a state} (32 sequences of six patterns), accumulation lowers TRE from 2.41 to 2.07\,mm, and
TRACE equals static accumulation (2.08\,mm), as P1 predicts. \emph{Across a real hidden change} (48 sequences,
six patterns of one state then six of another; mean change 2.8--3.9\,mm), static accumulation reaches 3.26\,mm
after the switch, against 2.35\,mm for the latest pattern alone. TRACE with the fixed prior needs about six
patterns to recover (2.59\,mm); with the event module it detects all 48 changes, names the hidden block in 45
and recovers within one pattern (2.38\,mm), at 8\,\% false alarms. A window of two patterns, chosen in
hindsight, gives 2.26\,mm: without tracks, TRACE's advantage reduces to principled forgetting.

\subsection{Real video}\label{sec:realvideo}
\emph{Deformation-following ground truth.} SIFT matches between consecutive structured-light scans, which
differ by only a small deformation, are chained into trajectories from the reference scan. Where chains and
direct reference-to-end matches coincide, they agree exactly.

\emph{Held-out specimens.} Two pre-registered held-out tests (specimens 2--3, then 4--5) produced no scorable
moved point: the scanner sees the liver at a grazing angle, and matches fail under large deformation or find
no texture. Both are inconclusive for moving tissue. On their static points every model-based method reports
spurious motion (specimen 5: TRACE 2.84\,mm, frozen bindings 1.77, per-frame 3.02, no motion 0.52), although
the stereo--scanner mismatch at rest there is as small as on specimen 1 (0.37\,mm).

\emph{Development specimen 1}, chained ground truth, 357 points (94 moved): TRACE 1.37\,mm (2.04 on
moved points), best track-free method 2.28 (3.96), frozen bindings 1.83 (2.43).

\emph{Mechanics against interpolation on real video} (all specimens seen; means over points,
Table~\ref{tab:d4d}). The GP interpolations were tuned on these recordings in hindsight, over 30 settings
each. Over all points of specimen 1, TRACE is the most accurate (1.37 against 1.45\,mm for the best GP). On
its moved points the best GP is better (1.63 against 2.04\,mm) and GP-anchor worse (2.27). In D4D the camera
watches the instrument, the regime in which interpolation matched mechanics in simulation (S3a). On static
points TRACE is better than both interpolations on specimens 2--3, but 1.0--1.3\,mm worse on specimen 5,
where it reproduces the static drift seen in simulation under local manipulation.

\emph{Restoring prior on real video.} TRACE-R, unchanged from v7, was run on these recordings once, under a
protocol committed beforehand \supp{Section~S5}. Its primary hypothesis, lower error than
TRACE at static points, failed: it was worse on all nine static segments, most on specimen 5 (5.51 against
2.84\,mm; Table~\ref{tab:d4d}). Part of the loss was a transfer error: the first D4D keyframe is the reference
scan, which TRACE pins, whereas TRACE-R pinned only its rest state. With its transient started at zero (post
hoc), TRACE-R was level with TRACE on specimens 1--3, but not on specimen 5, where its larger short-term freedom follows motion that the observations support.

\begin{table}[t]
\caption{D4D real video (development data): mean error (mm) over ground-truth points (357, 296 and 49); only
specimen 1 had scorable displaced points (94). GP rows: of 30 settings, the one with the lowest moved-point
error over segments, chosen in hindsight on these recordings. Bold: best method, excluding the no-motion
reference.}
\label{tab:d4d}
\centering\footnotesize
\begin{tabular}{lcccc}
\toprule
& \multicolumn{2}{c}{Specimen 1} & Sp.\ 2--3 & Sp.\ 5 \\
Method & all & moved & static & static \\
\midrule
No motion (scanner reference) & 2.58 & 5.85 & 0.56 & 0.52 \\
Anchor only & 2.93 & 6.13 & 2.45 & \textbf{1.41} \\
GP interpolation (oracle) & 1.45 & \textbf{1.63} & 2.60 & 1.87 \\
GP-anchor (oracle) & 1.66 & 2.27 & 2.66 & 1.57 \\
Frozen bindings & 1.83 & 2.43 & \textbf{1.87} & 1.77 \\
TRACE & \textbf{1.37} & 2.04 & 2.14 & 2.84 \\
TRACE-R (pre-registered) & 1.86 & 2.12 & 2.65 & 5.51 \\
TRACE-R, $\boldsymbol\xi_0=0$ (post hoc) & 1.40 & 2.04 & 2.18 & 5.23 \\
\bottomrule
\end{tabular}
\end{table}

\subsection{Calibration and runtime}
The split-conformal scale $\kappa_{95}$, fit on development runs only, gives 0.91 coverage of the 95\,\%
regions on the 240 unseen sequences of v5. It gave 0.94 in v2 (0.92--0.96 by scenario), 0.99 on the phantom
anatomy of v6 (conservative, since the scale was fit on the other shape) and 0.85 on real video. Frozen bindings
are nine times more overconfident than latent ones on real data (median NEES/3 of 149 vs 16), as
Proposition~\ref{prop:track} and P4 predict. The median runtime per keyframe (unoptimised Python) is
0.41\,s on a single sequence and 0.72\,s with eleven in parallel (95th percentile 1.12\,s; TRACE-R median 1.0\,s),
at 2\,Hz keyframes. The code is available to reviewers on request and will be made public on publication.

\section{Discussion}\label{sec:discussion}
\emph{When is the biomechanical model needed?} Interpolating the tracked points' displacements is a strong
competitor. When the camera follows the instrument (S3a), the tracks see a smooth motion and interpolation
is as accurate as the mechanical model; on real video, where the camera watched the grasper, the
interpolation tuned in hindsight was more accurate on moved points. The model earns its place in two situations: when the cause of the
deformation is out of view, as with the hidden support change, where it was better in 39--48 of 48
sequences on the two anatomies; and when targets move far, where its advantage grows with displacement. This
is the regime of surgical relevance: a target that moved several millimetres for a reason the camera did not
see.

\emph{Static targets and drift.} A sequential estimator can only lose on targets that do not move, and TRACE
did so under repeated transient manipulation. On development data the estimate at never-moving targets
drifts by 2--3\,mm over a minute, mostly in the rigid modes, which follow the view-dependent misfit of the
anchor shape and the persistent depth error. Restraining the rigid process noise reduces this drift only
partly and costs accuracy where the organ really moves. A restoring prior, which lets motion that the data
stop supporting decay, lowered static error on both geometries and kept the moved-target gains
(Section~\ref{sec:v7}), but under repeated manipulation it reduced the drift without removing it, as it
arises during each lift. On real video it failed: the spurious motion there is supported by biased observations, which no
motion prior removes. TRACE with the random-walk prior therefore remains our recommendation for video, and
the open problem is the observation model; candidate causes are a rigid slide following the
view-dependent misfit and one elastic body spanning several lobes.

\emph{What the confirmations taught.} Two development results did not survive testing on unseen seeds: an
attached-organ basis that looked better on 15 sequences, and the endpoint ordering of v5, where 60
development sequences predicted a strong time-averaged gain and a weak moved-target one, and the test showed
the opposite. A registration study that reports only the final configuration on its development data would
have reported both as successes. A third, the restoring prior, was confirmed on 480 simulated sequences and
then failed its first test on real video. Effects of a few tenths of a millimetre are not resolved by development sets
of this size. Conversely, the confirmed result held up on a second geometry with nothing re-tuned, with a
larger hidden-change effect on the phantom.

\emph{Limitations.} The linear reduced model limits the deformation magnitude; large lobe articulation, as in
DePoLL \cite{modrzejewski2019,neri2025} (11--24\,mm between states after rigid alignment), is out of scope. A
tracked camera is assumed, as provided by robot kinematics or an optically tracked laparoscope; the D4D poses
are optically tracked, so their error is part of the real-video results. Simulated pose error kept TRACE
ahead on moved targets, but a hand--eye error added to its static drift. The simulation used two geometries, an analytic shape and a phantom moulded from
one patient liver; variation across patient anatomies, and breathing, where v6 and v7 disagreed, are not
settled. The real-video evidence covers one cadaver protocol, its held-out tests were inconclusive for moving
tissue, and there is no in-vivo evaluation. Finally, against interpolation the gains are a few tenths of a
millimetre on average. They exceed 1\,mm only for targets displaced over 5\,mm, and under the hidden
support change on the phantom, yet they remove about a quarter of the moved-target errors above 5\,mm.

\section{Conclusion}
Sequential sparse-data registration should not pool surface data and should not freeze the material
identity of tracked points. Treating that identity as latent within a fixed-lag smoother over a reduced
biomechanical state lets tracks transport accumulated evidence through deformation, while a persistence-aware
error model keeps repeated stereo data from being over-counted. Tested in pre-registered studies against
mechanics-free interpolation of the same tracks, tuned in its favour, the biomechanical model proved
necessary for targets that move and, above all, when the cause of the motion is hidden from the camera, on
two organ geometries without re-tuning. In simulation a restoring motion prior at least halved its cost, a
drift at static targets under repeated manipulation, and kept these gains, but it failed on real video,
where TRACE remains our recommendation.

\ifdefined\ARXIV
\setcounter{section}{0}
\renewcommand{\thesection}{S\arabic{section}}
\renewcommand{\thesubsection}{\thesection.\Alph{subsection}}
\setcounter{table}{0}\renewcommand{\thetable}{S\arabic{table}}
\setcounter{equation}{0}\renewcommand{\theequation}{S\arabic{equation}}
\section*{Appendices}
\noindent Section~S1 proves the results of the Theory section for any positive definite
observation covariance; Section~S2 gives the numerical check on the reduced model. Section~S3 gives the
development evidence that led to the fixed motion prior (main text, Section~III-D), Section~S4 the
sensitivity of all methods to camera-pose error, and Section~S5 the restoring motion prior TRACE-R, its
confirmation (v7) and its test on real video. Equations, propositions and sections without an S refer to the main text.

\section{Proofs}
\subsection{Setting and notation}
Consider one track $j$ observed in keyframes $t=1,\dots,L$ under the linearised model: the bound surface
sample $X_j$, its normal $n_j$ and its tangent basis $T_j$ are fixed, and
\begin{equation}
 y_t = X_j + T\bdl + u_t + \epsilon_t,\qquad u_t=\Phib_j\bth_t,\qquad \epsilon_t\sim\mathcal N(0,R_t),
 \label{eq:model}
\end{equation}
with $R_t\succ0$ and $\epsilon_t$ independent over $t$ (correlated errors are the subject of
Proposition~2 and Corollary~2). We drop the index $j$: $T\in\mathbb R^{3\times2}$ has orthonormal columns,
$T^\top n=0$ and $TT^\top+nn^\top=I$. Stack $u=(u_1,\dots,u_L)\in\mathbb R^{3L}$, and let
$W=\mathrm{blockdiag}(R_1^{-1},\dots,R_L^{-1})$ and $A=\one_L\otimes T\in\mathbb R^{3L\times2}$, which has
full column rank. The information matrix of $(u,\bdl)$ is $\left[\begin{smallmatrix}W&WA\\A^\top W&A^\top
WA\end{smallmatrix}\right]$. With a flat prior on $\bdl$, marginalising $\bdl$ leaves the Schur complement
\begin{equation}
 G = W - WA\,(A^\top WA)^{-1}A^\top W
 \label{eq:G}
\end{equation}
as the information on $u$; $A^\top WA=\sum_tT^\top R_t^{-1}T\succ0$. The information on
$\bth=(\bth_1,\dots,\bth_L)$ is $J^\top GJ$ with $J=I_L\otimes\Phib_j$.

\begin{lemma}[Null space]\label{lem:null}
$G=W^{1/2}(I-\Pi)W^{1/2}$, where $\Pi$ is the orthogonal projector onto $\mathrm{range}(W^{1/2}A)$. Hence
$G\succeq0$, $\mathrm{null}(G)=\mathrm{range}(A)=\{(Ta,\dots,Ta):a\in\mathbb R^2\}$ and
$\mathrm{rank}\,G=3L-2$.
\end{lemma}
\begin{proof}
$\Pi=W^{1/2}A(A^\top WA)^{-1}A^\top W^{1/2}$ is symmetric and idempotent with range
$W^{1/2}\mathrm{range}(A)$, which gives the factorisation. Since $W^{1/2}$ is invertible, $Gv=0$ iff
$(I-\Pi)W^{1/2}v=0$ iff $W^{1/2}v\in\mathrm{range}(W^{1/2}A)$ iff $v\in\mathrm{range}(A)$. The rank follows
from $\dim\mathrm{range}(A)=2$.
\end{proof}

The linear functionals of $u$ that vanish on $\mathrm{range}(A)$ are spanned by the $3(L-1)$ components of
the differences $u_t-u_1$, $t=2,\dots,L$, and by the normal component $n^\top u_1$: all of them vanish on
$(Ta,\dots,Ta)$, and they are $3L-2$ linearly independent functionals. Lemma~\ref{lem:null} therefore says
that a track informs every relative displacement, one absolute normal component, and no tangential absolute
component.

\begin{lemma}[Stationary noise]\label{lem:stat}
Let $R_t=R$ for all $t$. Let $H\in\mathbb R^{L\times(L-1)}$ have orthonormal columns orthogonal to $\one_L$,
$U_c=L^{-1/2}\one_L\otimes I_3$ (common mode) and $U_d=H\otimes I_3$ (differences). Then
\begin{equation}
\begin{gathered}
 U_c^\top GU_d=0,\qquad U_d^\top GU_d=U_d^\top WU_d=I_{L-1}\otimes R^{-1},\\
 U_c^\top GU_c=\frac{nn^\top}{n^\top Rn}.
\end{gathered}
 \label{eq:stat}
\end{equation}
\end{lemma}
\begin{proof}
Here $W=I_L\otimes R^{-1}$ and $A^\top WA=L\,T^\top R^{-1}T$, so the subtracted term of \eqref{eq:G} is
$(\one\one^\top/L)\otimes M$ with $M=R^{-1}T(T^\top R^{-1}T)^{-1}T^\top R^{-1}$. It vanishes against $U_d$
because $\one^\top H=0$, which gives the first two identities, and $U_c^\top GU_c=R^{-1}-M$. This matrix is
symmetric, positive semidefinite and annihilates $T$, so it equals $\alpha nn^\top$. In the coordinates
$(T^\top x,n^\top x)$ the precision $R^{-1}$ becomes $[T\;n]^\top R^{-1}[T\;n]$, and $\alpha=n^\top(R^{-1}-M)n$
is the Schur complement of its $T$-block, that is, the inverse of the variance of $n^\top\epsilon$:
$\alpha=1/(n^\top Rn)$.
\end{proof}

In terms of the mean displacement $\bar u=L^{-1}\sum_tu_t$, the common-mode information is
$L\,nn^\top/(n^\top Rn)$: eliminating the binding projects the common-mode block on $nn^\top$, and leaves the
difference block as it would be for an unbound point.

\subsection{Proposition 1 (information content of a track)}
\begin{propA}
After elimination of $\bdl_j$, the $3L$ scalar observations of a track carry one absolute degree of freedom
(the normal offset at one reference time) and $3(L-1)$ relative degrees of freedom: full three-dimensional
information on $\Phib_j(\bth_t-\bth_s)$. A frozen binding claims rank-three absolute information, two of whose
dimensions are fabricated.
\end{propA}
\begin{proof}
By Lemma~\ref{lem:null}, $G$ has rank $3L-2$ and informs exactly the functionals $u_t-u_s=\Phib_j(\bth_t-
\bth_s)$ and $n^\top u_1=n^\top\Phib_j\bth_1$. The information on $\bth$, $J^\top GJ$, has the same rank
whenever $\Phib_j$ has full row rank, which holds at the surface samples of the reduced model
(Table~\ref{tab:prop1}). A frozen binding sets $\bdl\equiv0$ and uses $W$, of rank $3L$. The difference
$W-G=WA(A^\top WA)^{-1}A^\top W$ has rank two and lies in the tangential common mode, which the data cannot
separate from the binding offset $T\bdl$. If the true offset is $\bdl^*\neq0$, the residuals of the frozen
model are $T\bdl^*+\epsilon_t$, so the frozen track pulls every $u_t$ by $T\bdl^*$: it reads its birth-time
binding error as displacement, with an information it does not have (prediction P4).
\end{proof}

\subsection{Corollary 1 (transport)}
\begin{corA}
Tracks alive across a transition observe the increment with information $I_\Delta$. The effective process
noise becomes $Q_{\mathrm{eff}}=(Q^{-1}+I_\Delta)^{-1}$, so accumulated evidence survives deformation in the
directions the tracks observe and is forgotten elsewhere.
\end{corA}
\begin{proof}
Take two keyframes $s<t$ and the increment $\Delta=\bth_t-\bth_s$. Increment-only information arises, for
example, from tracks with a flat three-dimensional offset: Lemma~\ref{lem:null} with $T$ replaced by $I_3$
gives information only on differences, and for $L=2$ and stationary noise
$G=\tfrac12\left[\begin{smallmatrix}1&-1\\-1&1\end{smallmatrix}\right]\otimes R^{-1}$, so the factor on
$(\bth_s,\bth_t)$ is $\left[\begin{smallmatrix}1&-1\\-1&1\end{smallmatrix}\right]\otimes I_\Delta$ with
$I_\Delta=\tfrac12\sum_j\Phib_j^\top R_j^{-1}\Phib_j$. (For two-dimensional or persistence-aware bindings under
stationary noise, Lemma~\ref{lem:stat} splits the information into this increment part and an absolute
normal part, an ordinary measurement of the state, which can only add information.) In the linear Gaussian
model, let $\bth_s\sim\mathcal N(\mu_s,\Sigma_s)$ summarise all evidence up to $s$, let
$\Delta\sim\mathcal N(0,Q)$ be independent of $\bth_s$, and let the tracks contribute a Gaussian factor
$\exp\!\big(-\tfrac12(\Delta-d)^\top I_\Delta(\Delta-d)\big)$. Because this factor depends on $\Delta$ only,
the posterior of $(\bth_s,\Delta)$ factorises into the unchanged density of $\bth_s$ and a Gaussian density of
$\Delta$ with covariance $Q_{\mathrm{eff}}=(Q^{-1}+I_\Delta)^{-1}$. Hence $\bth_t=\bth_s+\Delta$ has
covariance $\Sigma_s+Q_{\mathrm{eff}}$: the random-walk prediction with $Q$ replaced by $Q_{\mathrm{eff}}$.
With $Q^{1/2}I_\Delta Q^{1/2}=V\mathrm{diag}(k_i)V^\top$,
\begin{equation}
 Q_{\mathrm{eff}}=Q^{1/2}V\,\mathrm{diag}\big(1/(1+k_i)\big)\,V^\top Q^{1/2}\preceq Q,
\end{equation}
so in whitened coordinates the process noise is unchanged in the directions the tracks do not observe
($k_i=0$) and vanishes in those they observe well ($k_i\to\infty$); there the evidence in $\Sigma_s$ is carried
through the transition.
\end{proof}

\subsection{Proposition 2 (persistent observation error)}
\begin{propB}
Let a static quantity be observed $k$ times with error $e_t$. If $e_t=p+n_t$, with persistent $p$ of variance
$\sigma_p^2$ and independent $n_t$ of variance $\sigma_n^2$, the information is
$k/(\sigma_n^2+k\sigma_p^2)\to1/\sigma_p^2$. If $e_t$ is stationary AR(1) with variance $\sigma^2$ and lag-one
correlation $\rho$, it is $\big(2+(k-2)(1-\rho)\big)/\big(\sigma^2(1+\rho)\big)$, which grows at the rate
$(1-\rho)/(1+\rho)$ of the independent case. A tracked change $y_{j,t}-y_{j,s}$ cancels $p$ and the binding
offset, so its information does not saturate.
\end{propB}
\begin{proof}
For a scalar $\mu$ observed as $\mu\one+e$ with $e\sim\mathcal N(0,C)$, the information is $\one^\top
C^{-1}\one$. (i) For $C=\sigma_n^2I+\sigma_p^2\one\one^\top$, Sherman--Morrison gives
$C^{-1}=\sigma_n^{-2}\big(I-\sigma_p^2\one\one^\top/(\sigma_n^2+k\sigma_p^2)\big)$, hence
$\one^\top C^{-1}\one=\sigma_n^{-2}\big(k-k^2\sigma_p^2/(\sigma_n^2+k\sigma_p^2)\big)=k/(\sigma_n^2+k\sigma_p^2)$,
which increases to $1/\sigma_p^2$. (ii) For $C_{st}=\sigma^2\rho^{|s-t|}$ with $|\rho|<1$, the precision is
tridiagonal, $C^{-1}=\big(\sigma^2(1-\rho^2)\big)^{-1}\,\mathrm{tridiag}(-\rho;\,1,1+\rho^2,\dots,1+\rho^2,1;\,
-\rho)$. Summing its entries,
\begin{equation}
\begin{aligned}
 \one^\top C^{-1}\one&=\frac{2+(k-2)(1+\rho^2)-2(k-1)\rho}{\sigma^2(1-\rho^2)}\\
 &=\frac{(1-\rho)\big(2+(k-2)(1-\rho)\big)}{\sigma^2(1-\rho)(1+\rho)},
\end{aligned}
\end{equation}
which is the stated expression; each further observation adds $(1-\rho)/(\sigma^2(1+\rho))$ instead of
$1/\sigma^2$. This ratio is the inverse of the covariance inflation $(1+\rho)/(1-\rho)$ of Section~III-B.
(iii) By \eqref{eq:model} with $\epsilon_t=p+n_t$, $y_t-y_s=\Phib_j(\bth_t-\bth_s)+n_t-n_s$: the persistent
part and the binding offset cancel, and the error variance $2\sigma_n^2$ per component does not involve
$\sigma_p^2$, so the information on changes has no floor.
\end{proof}

\subsection{Corollary 2 (persistence-aware binding)}
\begin{corB}
A two-dimensional binding leaves each track one absolute normal degree of freedom, read from the depth map.
Its information grows linearly with track length, but it carries the persistent error of the track's pixel;
together with depth, it can outweigh a one-time initial anchor and shift the whole trajectory, while the
relative constraints stay satisfied. With a three-dimensional offset whose normal component has prior
variance $\sigma_c^2$, the track's absolute normal information is bounded by $1/\sigma_c^2$, while its
$3(L-1)$ relative degrees of freedom are unchanged.
\end{corB}
\begin{proof}
Let $c$ be a common normal shift, $u_t\to u_t+cn$ for all $t$, and let $\beta$ be the information on $c$ left
by the two-dimensional binding after all other parameters are eliminated. Under stationary noise
$\beta=L/(n^\top Rn)$ by Lemma~\ref{lem:stat}, linear in $L$. If the normal error has a persistent part $p$ of
variance $\sigma_p^2$, Proposition~2 bounds the information actually available on $c$ by $1/\sigma_p^2$, so
for long tracks the model over-counts it by a factor that grows linearly with $L$; and since $p$ enters only
the common mode,
it shifts the estimated trajectory along $n$ without violating any relative constraint. Now add the normal
offset $\delta_n\sim\mathcal N(0,\sigma_c^2)$. It enters \eqref{eq:model} through the same column
$\one_L\otimes n$ as $c$, so the joint information of $(c,\delta_n)$ is
$\beta\left[\begin{smallmatrix}1&1\\1&1\end{smallmatrix}\right]+\mathrm{diag}(0,\sigma_c^{-2})$, and
eliminating $\delta_n$ leaves
\begin{equation}
 \beta-\frac{\beta^2}{\beta+\sigma_c^{-2}}=\frac{1}{\beta^{-1}+\sigma_c^2}<\frac1{\sigma_c^2}.
\end{equation}
Under stationary noise this is $L/(n^\top Rn+L\sigma_c^2)$, the persistent-plus-independent information of
Proposition~2 with $k=L$, $\sigma_n^2=n^\top Rn$ and $\sigma_p^2=\sigma_c^2$: the normal offset is the
persistent error, carried as a latent variable. Finally, $\delta_n$ is common to all keyframes and cancels in
every difference. Under stationary noise, with $B=[T\;n]$ and $W=I_L\otimes R^{-1}$, the subtracted term
of \eqref{eq:G} becomes
\begin{equation}
 (\one\one^\top)\otimes R^{-1}B\big(L\,B^\top R^{-1}B+\mathrm{diag}(0,0,\sigma_c^{-2})\big)^{-1}B^\top R^{-1},
\end{equation}
which vanishes against $U_d$ as in Lemma~\ref{lem:stat}, so the difference block is unchanged.
\end{proof}

\section{Numerical check on the reduced model}
The results were checked on the reduced model of the estimator mesh ($m=126$: 40 control points with three
modes each, plus six rigid modes) at five random surface samples, for $L=2,5,10$ and two noise models:
isotropic, $R=0.5^2I$\,mm$^2$, and stereo-like, $0.1$\,mm laterally and $0.6$\,mm along a viewing ray
$30^\circ$ off the normal (script \texttt{verify\_theory.py} in the paper's code). Table~\ref{tab:prop1} gives
the ranks.
Across all cases, the Schur complement on $\bth$ agrees with $J^\top GJ$ to a relative error of
$7\cdot10^{-16}$; the common--difference cross block of Lemma~\ref{lem:stat} is zero to $3\cdot10^{-16}$; the
difference block equals that of an unbound point to $1.3\cdot10^{-15}$; and the common-mode information along
the tangent plane is zero to $5\cdot10^{-16}$.

\begin{table}[h]
\caption{Proposition 1 on the reduced model: ranks of the information of one track (same at all five
surface samples). $G$: on $u$, \eqref{eq:G}; $J^\top GJ$: on $\bth$; common and difference: blocks of
Lemma~\ref{lem:stat} (comm., diff.); frozen: $\bdl\equiv0$; fabr.: dimensions fabricated by freezing, the
rank of $W-G$. Stereo: stereo-like anisotropic noise.}
\label{tab:prop1}
\centering\footnotesize
\setlength{\tabcolsep}{4pt}
\begin{tabular}{lrcccccc}
\toprule
Noise & $L$ & $G$ & $J^\top GJ$ & Comm. & Diff. & Frozen & Fabr. \\
\midrule
Isotropic & 2 & 4 & 4 & 1 & 3 & 6 & 2 \\
Isotropic & 5 & 13 & 13 & 1 & 12 & 15 & 2 \\
Isotropic & 10 & 28 & 28 & 1 & 27 & 30 & 2 \\
Stereo & 2 & 4 & 4 & 1 & 3 & 6 & 2 \\
Stereo & 5 & 13 & 13 & 1 & 12 & 15 & 2 \\
Stereo & 10 & 28 & 28 & 1 & 27 & 30 & 2 \\
\midrule
Predicted & $L$ & $3L-2$ & $3L-2$ & 1 & $3(L-1)$ & $3L$ & 2 \\
\bottomrule
\end{tabular}
\end{table}

\begin{table}[h]
\caption{Corollary 2: absolute normal information of one track (mm$^{-2}$), isotropic noise $0.5$\,mm,
$\sigma_c=0.7$\,mm. Formulas: $L/\sigma^2$ and $L/(\sigma^2+L\sigma_c^2)$.}
\label{tab:cor2}
\centering\footnotesize
\begin{tabular}{rcccc}
\toprule
$L$ & 2D binding & $L/\sigma^2$ & 3D offset, normal prior & Formula \\
\midrule
2 & 8.00 & 8.00 & 1.626 & 1.626 \\
5 & 20.00 & 20.00 & 1.852 & 1.852 \\
10 & 40.00 & 40.00 & 1.942 & 1.942 \\
50 & 200.00 & 200.00 & 2.020 & 2.020 \\
\midrule
\multicolumn{3}{l}{Bound $1/\sigma_c^2$} & 2.041 & \\
\bottomrule
\end{tabular}
\end{table}

Corollary~2 (Table~\ref{tab:cor2}) holds to a relative error of $3\cdot10^{-14}$, and the three-dimensional
offset changes the difference block by $1.3\cdot10^{-15}$. For Corollary~1, 30 tracks in one surface patch
with a flat three-dimensional offset, observed in two keyframes, were combined with the estimator's elastic
prior and process noise. Their information has the increment-only form
$\left[\begin{smallmatrix}1&-1\\-1&1\end{smallmatrix}\right]\otimes I_\Delta$ to $2\cdot10^{-16}$, and the
information of $\bth_t$ after marginalising $\bth_s$ equals $(\Sigma_s+Q_{\mathrm{eff}})^{-1}$ to
$2\cdot10^{-13}$. One patch observes 21 of the 126 directions; $\mathrm{tr}\,Q_{\mathrm{eff}}/\mathrm{tr}\,
Q=0.98$, so most of the process noise lies in directions this patch does not see, where it is not reduced.
Proposition~2 holds to $3\cdot10^{-16}$ for $k=2,5,10,50$, for two persistent-plus-independent settings and
for $\rho=0.44$ and $0.85$.

\section{Why the motion prior is fixed}
The optional module of Section~III-D (block-wise selection of an inflated process noise by tempered marginal
likelihood) was part of TRACE in the pilot study, on development seeds 1--3. Table~\ref{tab:events} compares
it with the fixed motion prior, and with a variant that inflates only the modes near the current view.

\begin{table}[h]
\caption{Pilot on development sequences, 10\,\% coverage: mean TRE (mm) over all targets.}
\label{tab:events}
\centering\footnotesize
\setlength{\tabcolsep}{4pt}
\begin{tabular}{lcccc}
\toprule
Scenario & Static acc. & Block events & Local events & Fixed $Q$ \\
\midrule
S3, seeds 1--3 & \textbf{2.95} & 3.99 & 3.59 & 3.19 \\
S4, seeds 1--3 & 2.89 & 2.84 & 2.84 & \textbf{2.50} \\
S2, seed 1 & 3.66 & \textbf{2.70} & \textbf{2.70} & \textbf{2.70} \\
\bottomrule
\end{tabular}
\end{table}

The selector fired where nothing hidden had changed: the hidden block was selected five to nine times per
S3 sequence, which has no hidden event, and the rigid block at 65--71 of 120 transitions in S4, because
breathing moves the liver almost rigidly. The hidden change of S2 was never selected, yet the fixed prior
recovered from it, because tracks observe the deformation it causes at the surface. Every selection inflates
a whole block and discards accumulated evidence in directions that the current data cannot re-supply. On the
targets that moved more than 3\,mm in S4 seed~1, the fixed prior gave 1.87\,mm, block events 2.69\,mm and
static accumulation 3.14\,mm: deformation that tracks see needs no inflation (Corollary~1).

The pre-registered confirmation v1 (unseen seeds 4--6, 45 sequences) still ran TRACE with the module and the
fixed prior as an ablation, and predicted that the two would be equal. The module was worse by 0.10\,mm in
time-averaged TRE (better in 5 of 45 sequences, $p=0.041$), mostly under breathing ($+0.38$\,mm), through
false hidden-block selections. Inflation is needed only where no current data observe the change, as on the
SDC phantom, which has no video. The module is therefore off by default and used only there; confirmations
v2--v7 used the fixed prior (in v7 also as the basis of TRACE-R, Section~S5).

\section{Sensitivity to camera-pose error}
All methods take the camera poses as given. To measure how sensitive they are to pose error, the v5 test
sequences of the deforming scenarios S2, S3, S3a and S4 at 10\,\% coverage (64 sequences) were re-run with
every acquisition mapped to the world frame through an erroneous camera pose, with all methods frozen as in
v5. The error is a rigid motion about the camera centre, shared by the depth points and the tracks of one
keyframe and applied to the anchor acquisition as well; the ground truth is unchanged. Two error models were
used. \emph{Jitter}: an independent error per keyframe, with a rotation of $0.2^\circ$ and a translation of
0.5\,mm (standard deviation per axis), which is pessimistic for an optically tracked laparoscope or robot
kinematics. \emph{Hand--eye}: a constant error of the camera-to-tracker calibration, $0.5^\circ$ and 1\,mm
in a random direction per sequence, which becomes a smooth, time-varying error in the world frame as the
camera turns. They displace the observed surface by 1.07\,mm (5--95\,\% of keyframes: 0.40--1.90\,mm) and
1.45\,mm (0.47--2.35\,mm) on average. The analysis is secondary and was not pre-registered.

\begin{table}[h]
\caption{Camera-pose error: TRE (mm) on moved ($>3$\,mm) and static ($<1$\,mm) targets, mean over the 64
sequences (v5 test seeds; S2, S3, S3a, S4; 10\,\% coverage); best in bold. Bottom: TRACE minus each
interpolation on moved targets, mean (sequences in which TRACE is better / sequences with moved targets).}
\label{tab:pose}
\centering\footnotesize
\setlength{\tabcolsep}{3pt}
\begin{tabular}{lcccccc}
\toprule
& \multicolumn{2}{c}{No error} & \multicolumn{2}{c}{Jitter} & \multicolumn{2}{c}{Hand--eye} \\
\cmidrule(lr){2-3}\cmidrule(lr){4-5}\cmidrule(lr){6-7}
Method & Moved & Static & Moved & Static & Moved & Static \\
\midrule
Anchor only & 5.99 & 3.91 & 5.96 & 4.04 & 6.19 & 4.35 \\
Static acc. & 4.94 & \textbf{3.87} & 4.90 & \textbf{3.93} & 5.20 & \textbf{4.26} \\
GP & 4.54 & 4.04 & 4.61 & 4.22 & 4.79 & 4.41 \\
GP-anchor & 4.69 & 3.98 & 4.77 & 4.20 & 4.96 & 4.37 \\
TRACE & \textbf{4.16} & 4.04 & \textbf{4.14} & 4.02 & \textbf{4.49} & 4.50 \\
\midrule
TRACE $-$ GP & \multicolumn{2}{c}{$-0.38$ (44/62)} & \multicolumn{2}{c}{$-0.46$ (45/62)} & \multicolumn{2}{c}{$-0.30$ (43/62)} \\
TRACE $-$ GP-anchor & \multicolumn{2}{c}{$-0.53$ (44/62)} & \multicolumn{2}{c}{$-0.62$ (50/62)} & \multicolumn{2}{c}{$-0.46$ (43/62)} \\
\bottomrule
\end{tabular}
\end{table}

Table~\ref{tab:pose} gives the results. Per-keyframe jitter left TRACE unchanged ($-0.02$\,mm on moved
targets and time-averaged), whereas it raised the time-averaged error of the two interpolations by 0.16 and
0.21\,mm, which use no depth after the anchor and so rely on the tracks of single keyframes. TRACE's lead on
moved targets therefore grew, from $-0.38$ and $-0.53$\,mm to $-0.46$ and $-0.62$\,mm (TRACE better in 50 of
62 sequences against GP-anchor). The smoother averages independent errors over its window and over the
depth of every keyframe. A constant hand--eye error cannot be averaged out. It raised the error of every
method, by 0.21--0.33\,mm on moved targets and by 0.34--0.42\,mm time-averaged, TRACE's the most ($+0.33$ and
$+0.42$\,mm). TRACE kept the lowest error on moved targets ($-0.30$ and $-0.46$\,mm against the two
interpolations), but its static error rose most ($+0.46$\,mm, to 4.50\,mm, against 4.37--4.41\,mm for the
interpolations), and its time-averaged error became level with theirs (4.46 against 4.45--4.46\,mm). A
calibration error that rotates with the camera makes the observed surface appear to move as the camera
sweeps, and TRACE, which follows the current data, partly follows this apparent motion. This is consistent
with the static drift of Section~VI-B, and it is the same limitation. With a tracked camera of this accuracy
the conclusions of the paper are unchanged, but hand--eye calibration error enters every method's error
directly and should be kept small.

\section{The restoring motion prior (TRACE-R) and confirmation v7}
\subsection{Model}
TRACE's random walk, $\bth_t-\bth_{t-1}\sim\mathcal N(0,Q)$, keeps whatever the data stop constraining; over a
minute of 2\,Hz keyframes its prior standard deviation grows to $\sqrt{120}\approx11$ times the per-keyframe
one. TRACE-R writes $\bth_t=\boldsymbol\eta_t+\boldsymbol\xi_t$ with
\begin{align}
 \boldsymbol\eta_t-\boldsymbol\eta_{t-1}&\sim\mathcal N(0,Q_p),\nonumber\\
 \boldsymbol\xi_t-a\,\boldsymbol\xi_{t-1}&\sim\mathcal N\big(0,(1-a^2)Q_\xi\big),
 \label{eq:ou}
\end{align}
$a=e^{-\Delta t/\tau_{\mathrm r}}$. The registration prior acts on $\boldsymbol\eta_0$, and
$\boldsymbol\xi_0\sim\mathcal N(0,Q_\xi)$, so $\boldsymbol\xi_t$ has covariance $Q_\xi$ at all times. With
$\tau_{\mathrm r}=5$\,s, $\Delta t=0.5$\,s, $Q_p=0.3^2Q$ and $Q_\xi=20Q$ on elastic and rigid modes alike, the
per-keyframe increment of $\bth$ has covariance $Q_p+2(1-a)Q_\xi\approx3.9\,Q$: fast motion is followed about
twice as freely as by TRACE. But the transient excursion is bounded by $Q_\xi$, motion that the data stop
supporting decays with time constant $\tau_{\mathrm r}$, and only the rest state accumulates, with 0.3 times
TRACE's per-keyframe standard deviation.

\subsection{Marginalisation}
The augmented chain $(\bth_t,\boldsymbol\eta_t)$ is Markov with the one-step factor of~\eqref{eq:ou}. In a window
of $W$ keyframes the rest states $\boldsymbol\eta_2,\dots,\boldsymbol\eta_W$ enter no data term. They are
eliminated in closed form: the Schur complement of the chain precision onto
$(\boldsymbol\eta_1,\bth_1,\dots,\bth_W)$ depends only on $W$ and is precomputed, and the eliminated rest
states follow from the others by a fixed linear map. Only the oldest keyframe's rest state is a window
variable. When that keyframe leaves the window, its pair $(\bth,\boldsymbol\eta)$ is marginalised jointly by a
Schur complement, as in Section~III-C. The estimate equals that of the explicit augmented window to
$3\cdot10^{-9}$\,mm. The median runtime is 1.3--1.5 times TRACE's, against 3.2 times for the explicit window.

\subsection{Development}
The parameters were chosen on development seeds only (16--47, the seeds of v5 and v6), in three rounds on 130
sequences of both geometries. They covered $\tau_{\mathrm r}\in\{2,5,15\}$\,s, $Q_p=p^2Q$ with
$p\in\{0.15,0.3,0.6\}$, and $Q_\xi=nQ$ with $n\in\{5,10,20,80\}$, separately for elastic and rigid modes. Before
the last round the selection rule was fixed: the smallest mean over the geometries of [static minus anchor
alone] + [moved minus TRACE], subject to S2 moved targets no more than 0.1\,mm worse than TRACE on each geometry.
Variants with a smaller rigid transient removed more of the drift, but they cost 0.16--0.24\,mm on S2 on the
phantom and violated the constraint: the rigid freedom that drifts under manipulation is the freedom the hidden
support change needs. On development data the static excess under manipulation arises largely while the
instrument lifts the tissue: in the free-floating basis an elastic mode with rigid counter-motion explains the
lift and spreads part of it onto static targets.

\subsection{Confirmation v7}
The protocol, with the frozen method, five co-primary hypotheses, a decision rule, a power analysis and
predictions, was committed before any test sequence existed. The test used seeds 48--63 on both geometries,
480 sequences, with TRACE, GP, GP-anchor and the anchor alone frozen from v5. Every hypothesis had to hold
for every comparison on both geometries (intersection--union), with Holm correction over the five.
Table~\ref{tab:v7} gives the results.

\begin{table}[h]
\caption{Confirmation v7: TRACE-R minus comparator, mean TRE difference (mm), analytic shape / phantom liver;
one-sided paired Wilcoxon tests over sequences, Holm over H1--H5. NI: non-inferiority, margin $+0.1$\,mm.}
\label{tab:v7}
\centering\footnotesize
\setlength{\tabcolsep}{3pt}
\begin{tabular}{llcc}
\toprule
& Endpoint, comparator & Difference & Holm $p$ \\
\midrule
H1 & static, TRACE & $-0.12$ / $-0.12$ & $8\cdot10^{-13}$ \\
H2 & static, anchor alone (NI) & $-0.21$ / $-0.16$ & $8\cdot10^{-8}$ \\
H3 & static in S3/S3a, anchor alone (NI) & $+0.10$ / $+0.06$ & 0.69 \\
H4 & moved, TRACE (NI) & $-0.17$ / $-0.05$ & \\
   & moved, GP & $-0.35$ / $-0.40$ & \\
   & moved, GP-anchor & $-0.59$ / $-0.64$ & $2\cdot10^{-6}$ \\
H5 & moved in S2, GP & $-0.48$ / $-0.55$ & \\
   & moved in S2, GP-anchor & $-1.06$ / $-1.04$ & $7\cdot10^{-7}$ \\
\bottomrule
\end{tabular}
\end{table}

H1, H2, H4 and H5 were confirmed and H3 was not, as predicted, so by the pre-registered rule the restoring
prior was adopted as a remedy. Under repeated transient manipulation the drift was reduced, not removed. The
static excess over the anchor alone in S3/S3a fell from $+0.33$ / $+0.28$\,mm (TRACE) to $+0.10$ /
$+0.06$\,mm, and in the last fifth of the sequence from $+0.79$ / $+0.49$ to $+0.39$ / $+0.12$\,mm.

Three secondary predictions failed. TRACE itself was not worse than the anchor alone on static targets overall
($-0.08$ / $-0.04$\,mm; non-inferior post hoc, $p=2\cdot10^{-4}$ / $3\cdot10^{-5}$), so the overall static
failure of v5 and v6 did not replicate on these seeds. On the analytic shape, their anchor registration is
0.2--0.3\,mm worse on static targets in every scenario. H2 therefore shows that TRACE-R is non-inferior to the
anchor alone, but not, on these seeds, that the restoring prior is needed for it; the evidence for the
remedy is H1 and the reduction under manipulation. In S2 on the phantom, TRACE-R was non-inferior to TRACE after
all ($+0.055$\,mm, $p=0.018$, uncorrected; predicted not to be). And under breathing on the phantom, GP-anchor was
not better than TRACE-R ($-0.21$\,mm for TRACE-R), unlike in v6. Coverage of the 95\,\% regions with the v5
conformal scale was 0.93 / 0.995 (TRACE 0.91 / 0.99), and the median runtime 1.03 / 1.00\,s per keyframe with
eleven sequences in parallel (TRACE 0.78 / 0.76\,s). Post hoc, of the moved target-frames 22 / 10\,\% had an
error above 5\,mm with TRACE-R, against 24 / 11\,\% with TRACE, 29 / 14\,\% with GP, 33 / 18\,\% with GP-anchor and
52 / 44\,\% with the anchor alone.

\subsection{Real video}
TRACE-R had never been run on the D4D recordings when its real-video test was fixed in a protocol and committed.
All six recordings of Table~II were development data for the D4D pipeline, but none of TRACE-R's parameters had
been chosen on real data. TRACE-R was TRACE as used on D4D plus the restoring prior of v7, with
$\Delta t=0.2$\,s, the D4D keyframe interval, so that $\tau_{\mathrm r}=5$\,s is physical time. The re-run of
TRACE reproduced its stored results exactly. Errors are means over ground-truth points.

\begin{table}[h]
\caption{TRACE-R on D4D real video: mean error (mm) over ground-truth points. Specimen 1: chained ground truth,
moved $>3$\,mm; specimens 2--3 and 5: static recordings. The $\Delta t=0.5$\,s variant was declared in the
protocol, descriptive only; last row: post hoc.}
\label{tab:d4dr}
\centering\footnotesize
\setlength{\tabcolsep}{4pt}
\begin{tabular}{lcccc}
\toprule
& \multicolumn{2}{c}{Specimen 1} & Sp.\ 2--3 & Sp.\ 5 \\
Method & all & moved & static & static \\
\midrule
Anchor only & 2.93 & 6.13 & 2.45 & 1.41 \\
TRACE & 1.37 & 2.04 & 2.14 & 2.84 \\
TRACE-R ($\Delta t=0.2$\,s, pre-registered) & 1.86 & 2.12 & 2.65 & 5.51 \\
TRACE-R ($\Delta t=0.5$\,s, variant) & 1.94 & 2.27 & 2.70 & 5.95 \\
TRACE-R, $\boldsymbol\xi_0=0$ (post hoc) & 1.40 & 2.04 & 2.18 & 5.23 \\
\bottomrule
\end{tabular}
\end{table}

The primary hypothesis, lower error than TRACE on the nine static segments (one-sided Wilcoxon), failed: TRACE-R was
worse on all nine (mean $+1.37$\,mm per segment, $p=1$). Of the secondary predictions, the moved points of
specimen 1 held ($+0.09$\,mm against TRACE, cluster-bootstrap 95\,\% interval $[-0.03,+0.18]$). The other two
failed: on specimen 5 the excess over the anchor alone nearly tripled instead of shrinking ($+4.11$ against
$+1.44$\,mm), and over all specimen-1 points TRACE-R lost 0.48\,mm.

Part of the loss is a transfer error found after the run. The first D4D keyframe is the reference scan, so
TRACE's first state is pinned (first-state prior $\times100$ and 0.2\,mm in displacement space). TRACE-R applies
that prior to $\boldsymbol\eta_0$ only and leaves $\boldsymbol\xi_0\sim\mathcal N(0,Q_\xi)$ free. With D4D's
first-state prior, $Q_\xi$ is the larger covariance, so the first state is effectively free. Post hoc, with
$\boldsymbol\xi_0\sim\mathcal N(0,10^{-4}Q_\xi)$, TRACE-R was level with TRACE on specimens 1--3. On specimen 5
it kept nearly all of its excess, which grew from segment to segment ($+0.8$, $+3.2$, $+4.5$\,mm against TRACE).

Starting the transient at zero is not a neutral default. On simulated development sequences (one per scenario
and coverage on each anatomy), it changed TRACE-R's time-averaged error by less than 0.3\,mm except under
breathing. There it cost 0.3--1.0\,mm on the analytic shape and gained about 0.1\,mm on the phantom. Simulated
breathing starts at one end of its cycle, so the first state is not the state the motion returns to; on D4D it
is. Which start is right depends on whether the anchor is taken at rest.

On specimen 5 the spurious motion is supported by the observations; it is not drift of directions that the data stop
constraining. A restoring prior has nothing to restore while the data support the motion, and its per-keyframe
freedom, $Q_p+2(1-a)Q_\xi\approx1.7\,Q$ at 5\,Hz, lets it follow such motion faster than TRACE's random walk.
A remedy confirmed on 480 simulated sequences thus failed on real video: the simulated observation model misses
what drives the real spurious motion. Candidate causes are a rigid slide that follows view-dependent misfit, and
one elastic body spanning several lobes, which spreads the pull on one lobe to the others.

\fi

\section*{Acknowledgment}
The authors led the conception of the study, the mathematical derivations, the experimental design and the
verification of all results. Under their direction and with every output checked by them, large language
models assisted with the software implementation, the figure scripts and the drafting and editing of the text
in all sections (Claude Code with Claude Opus, Anthropic), and with the review of drafts (Gemini,
Google). The authors are fully responsible for the content.

\bibliographystyle{IEEEtran}

\end{document}